\documentclass[10pt,twocolumn,letterpaper]{article}

 \usepackage{cvpr}              

\usepackage[T1]{fontenc}
\definecolor{cvprblue}{rgb}{0.21,0.49,0.74}
\usepackage[pagebackref,breaklinks,colorlinks,allcolors=cvprblue]{hyperref}

\usepackage{multirow}
\usepackage{algorithm}
\usepackage{algpseudocode}
\makeatletter
\providecommand{\theHALG@line}{}
\renewcommand{\theHALG@line}{\thealgorithm.\arabic{ALG@line}}
\makeatother
\usepackage{amsmath}
\usepackage{amssymb}
\usepackage{pifont}
\newcommand{\cmark}{\ding{51}}
\newcommand{\xmark}{\ding{55}}
\usepackage{booktabs}
\usepackage{adjustbox}
\usepackage{makecell}
\usepackage{multirow}
\usepackage{newfloat}
\usepackage{listings}
\usepackage{colortbl}
\usepackage{tabularx}
\definecolor{wine}{RGB}{140,24,42}
\colorlet{firstc}{wine!25}
\colorlet{secondc}{wine!11}
\usepackage{pifont}
\definecolor{cmarkblue}{RGB}{46,160,67}
\definecolor{xmarkorange}{RGB}{214,39,40}
\definecolor{pmarkorange}{RGB}{230,145,30}
\providecommand{\cmark}{}\renewcommand{\cmark}{\textcolor{cmarkblue}{\ding{51}}}
\providecommand{\xmark}{}\renewcommand{\xmark}{\textcolor{xmarkorange}{\ding{55}}}
\providecommand{\pmark}{}\renewcommand{\pmark}{\textcolor{pmarkorange}{$\triangle$}}

\newcommand{\first}[1]{\cellcolor{firstc}\textbf{#1}}
\newcommand{\second}[1]{\cellcolor{secondc}#1}
\DeclareCaptionStyle{ruled}{labelfont=normalfont,labelsep=colon,strut=off} 
\floatstyle{ruled}
\newfloat{listing}{tb}{lst}{}
\floatname{listing}{Listing}

\usepackage{booktabs}
\usepackage{adjustbox}

\def\confName{CVPR}
\def\confYear{2027}

\title{Toward Accurate and Generalized Multi-View 3D Object Removal with Diffusion}

\author{
Xihao Guo$^{1}$ \quad
Weiguang Zhao$^{3,2}$ \quad
Siyuan Wang$^{3,2}$\\[4pt]
Zefan Wang$^{3}$ \quad
Rui Zhang$^{3}$ \quad
Kaizhu Huang$^{*1}$\\[4pt]
$^{1}$Duke Kunshan University \quad
$^{2}$University of Liverpool\quad
$^{3}$Xi'an Jiaotong-Liverpool University\\
{\small $^{*}$Corresponding author}
}

\begin{document}
\raggedbottom
\maketitle
\begin{abstract}
Multi-view 3D object removal relies on inpainted views with varying reliability. Existing methods either propagate unreliable pseudo-supervision or discard useful observations through binary selection, resulting in inconsistent geometry and degraded cross-view reconstruction quality. In this work, we make an early attempt to propose a novel diffusion-based generative framework capable of learning  continuous confidence distributions over inpainted regions,  improving cross-view reliability and consistency. Concretely, we initialize view confidence from lightweight 3D Gaussian Splatting and employ NeRF to identify multiple trustworthy confidence distributions. These distributions are distilled into a generative conditional diffusion model; this leads to confidence refinement even on unseen scenes, thus enabling accurate and generalized multi-view object removal. To overcome the challenge of limited high-quality data, we further introduce a synthetic data generation engine for constructing a controlled multi-view object removal dataset that proves vital for improving removal performance. Experiments on synthetic and captured benchmarks demonstrate strong generalization to unseen scenes, with our method consistently outperforming the strongest competing approach on all three datasets and reducing Masked FID and warping error by an average of 20.3\% and 20.5\%, respectively. Our code and dataset will be released.

\end{abstract}
    
\section{Introduction}
\begin{figure}[t]
    \centering
    \includegraphics[width=1\linewidth]{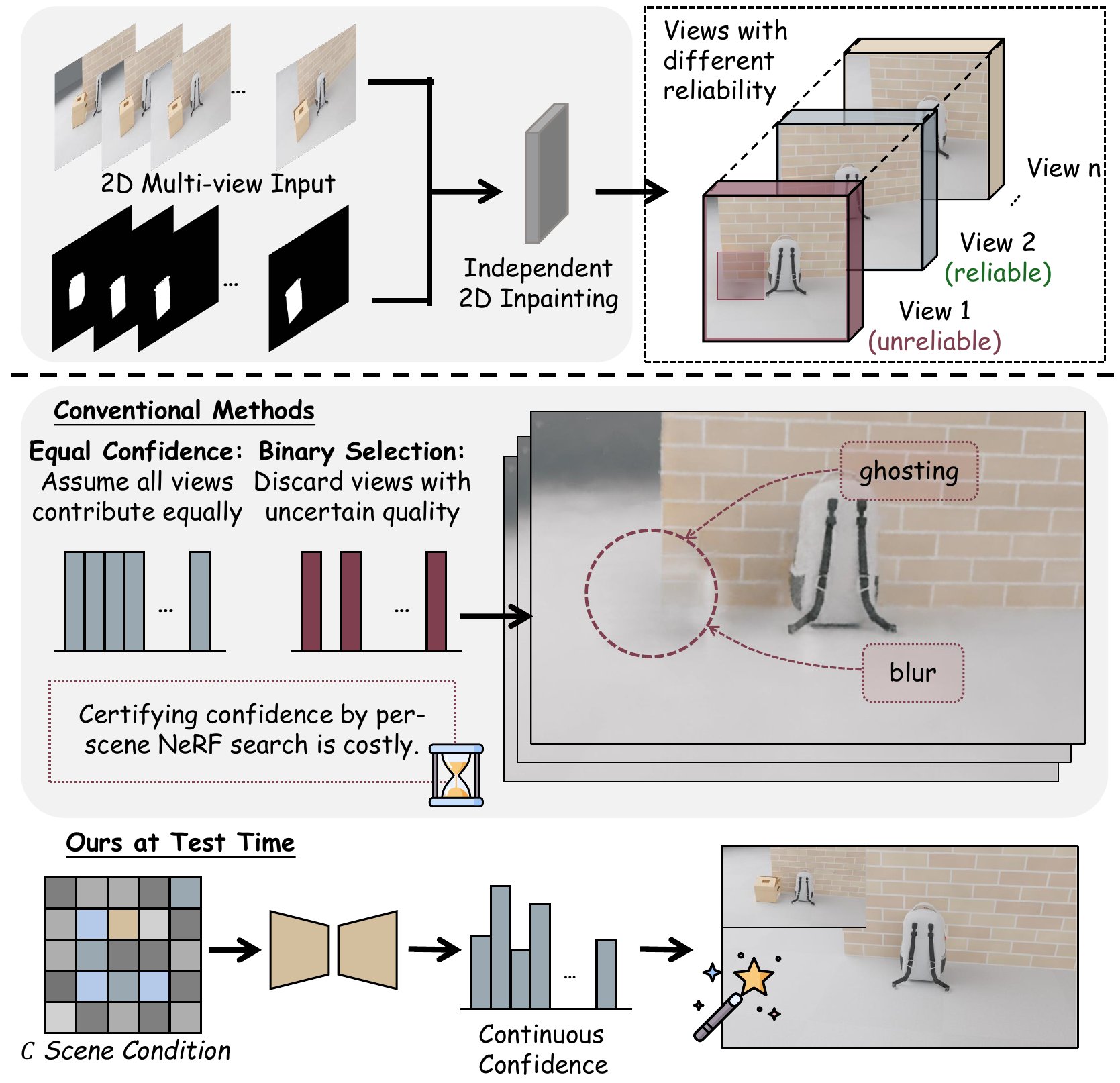}
    \caption{Motivation of diffusion-based generative continuous confidence modeling for multi-view
object removal.}
\vspace{-1.5em}
    \label{fig:ladder}
\end{figure}
Recent advances in Neural Radiance Fields (NeRF)~\cite{mildenhall2021nerf} and 3D Gaussian Splatting (3DGS)~\cite{kerbl20233dgs} have enabled high-quality 3D reconstruction and novel-view synthesis. However, existing approaches typically rely on independently generated inpainted views to recover the removed regions. Since these views are produced without explicit 3D constraints, their reliability can vary substantially across viewpoints, leading to inconsistent geometry, appearance, and depth after reconstruction. Therefore, how to estimate and utilize the reliability of inpainted views remains a fundamental challenge for accurate 3D object removal.

In general, 3D object removal from multi-view scenes poses four key challenges (as shown in Fig.~\ref{fig:ladder}). First, independently inpainted views often exhibit inconsistent geometry, texture, and depth across viewpoints. Existing methods commonly assign equal confidence to all inpainted views or adopt hard view selection~\cite{weder2023removing}, where each inpainted view is either retained or discarded according to a confidence score or a predefined threshold. They may either propagate unreliable pseudo-supervision or discard useful observations. Second, although reconstruction feedback provides a more reliable assessment of view confidence, directly optimizing confidence distributions through repeated NeRF reconstruction is prohibitively expensive, requiring costly per-scene search and limiting its applicability to unseen scenes~\cite{barron2022mip}. Lightweight alternatives such as 3DGS enable efficient exploration, but may provide less reliable certification under challenging conditions~\cite{sabour2025spotlesssplats}. Therefore, an effective strategy should balance efficient confidence exploration with accurate reconstruction-based verification. Third, our reconstruction-certified search reveals that a single scene can admit multiple distinct confidence distributions with comparable reconstruction quality. In such a multimodal setting, deterministic regression tends to average different expert solutions, whereas conditional diffusion models are better suited to modeling the full output distribution~\cite{han2022card, lei2026boosting, wang2026nexco}. Finally, progress is hindered by the lack of controlled multi-view object-removal datasets with scene-matched object-present and object-free observations. Existing benchmark datasets are typically small because capturing scene-matched multi-view object-present and object-free observations is difficult. These datasets often lack masks, depth, camera parameters, and held-out clean views required for controlled training and evaluation.

To address these challenges, we propose a novel reconstruction-aware confidence refinement framework with conditional diffusion generation for multi-view 3D object removal. During offline training, the framework discovers NeRF-certified confidence experts through an efficient reconstruction-certified search and distills them into a cross-scene generative model. During inference, the learned model directly generates confidence distributions for unseen scenes. Specifically, our framework consists of three stages. First, a lightweight 3DGS efficiently extracts geometric, photometric, depth, visibility, and diversity cues to construct an initial continuous confidence distribution $\mathbf{w}_0$. Second, we perform an offline proxy-to-full NeRF expert search, where low-cost reconstructions first screen candidate confidence distributions and NeRF reconstructions subsequently certify a set of expert distributions. Third, these per-scene experts are distilled into a diffusion model that learns the conditional distribution of NeRF-certified confidence refinements. Given an unseen scene, the model samples a continuous confidence distribution from the learned conditional diffusion prior, replacing repeated per-scene expert search with efficient generative refinement
followed by a single final NeRF reconstruction. Furthermore, to support reconstruction-aware training and controlled evaluation, we construct CoRe-MV, a synthetic multi-view object-removal dataset containing scene-matched object-present and object-free observations, pixel-accurate masks, metric depth maps, and exact camera parameters. Our diverse synthetic dataset significantly lifts up the performance and proves vital for training a generalized  object-removal model.

Our main contributions are summarized as follows:

\begin{itemize}
    \item We formulate multi-view object removal as continuous confidence
    distribution learning, preserving partially reliable inpainted observations
    beyond equal confidence or binary selection.

    \item We introduce a reconstruction-certified expert generation framework
    that combines 3DGS initialization with proxy and full NeRF verification
    to obtain multiple near-optimal confidence distributions.

    \item We propose a cross-scene conditional diffusion model that distills
    NeRF-certified experts and generates valid confidence distributions for
    unseen scenes without per-scene search or deterministic mode averaging.

    \item We construct CoRe-MV, a controlled multi-view object-removal dataset
    with scene-matched object-present and object-free renderings and complete
    supervision.
\end{itemize}

\vspace{8.4pt}%
\vspace{0pt}%
\section{Related Work}
\noindent\textbf{3D Object Removal.} Unlike 2D inpainting and editing~\cite{ju2024brushnet,zhuang2024task,yu2018generative,liu2018image,yu2019free,cao2023zits,wan2021high,lugmayr2022repaint,wang2026rethinking}, 3D object removal restores both appearance and geometry while maintaining consistency across input and novel views. Existing methods commonly integrate segmentation~\cite{kirillov2023segment,ravi2025sam} and image inpainting~\cite{LaMa2022} models into NeRF-based reconstruction~\cite{mirzaei2023spinnerf,wang2024innerf}, or adopt 3D Gaussian Splatting~\cite{kerbl20233dgs} for efficient and explicit scene editing. These approaches~\cite{chen2024mvip,lu2024view,dong2023vica,ni2025homer,wang2024learning,wang2026inpaint360gs} mainly differ in how multi-view completions are generated and incorporated into the 3D representation. 
Recent methods further complete unseen geometry via point-cloud completion~\cite{lee2026gpgs}
or perform removal in an intrinsic space to handle view-dependent appearance~\cite{zhao2026goris}.
However, independently inpainted regions can exhibit substantially different reliability across views, which is not sufficiently captured by uniform supervision or representation-level refinement alone. In contrast, our method explicitly models their relative reliability using continuous confidence distributions and learns reconstruction-aware refinement across scenes.

\noindent\textbf{View Confidence Modeling.}
View selection has been widely studied in 3D reconstruction to retain informative observations based on scene coverage, viewpoint diversity, uncertainty, or information gain~\cite{schoenberger2016sfm,schonberger2016mvs,xiao2024nerf, xue2026gavis, gottwald2026primu,pan2022activenerf,jiang2024fisherrf}. In 3D object removal, Weder et al.~\cite{weder2023removing} iteratively discard low-confidence inpainted views, while RePaintGS~\cite{seo2025repaintgs} adjusts their contributions according to similarity with a selected reference completion. In contrast, our method preserves partially reliable observations through continuous confidence distributions and learns a cross-scene generative refinement model from reconstruction-certified experts, rather than relying on hard selection, a single reference completion, or test-time confidence search.

\section{Method}
\label{sec:method}

\begin{figure*}[h]
    \centering
    \includegraphics[width=1\linewidth]{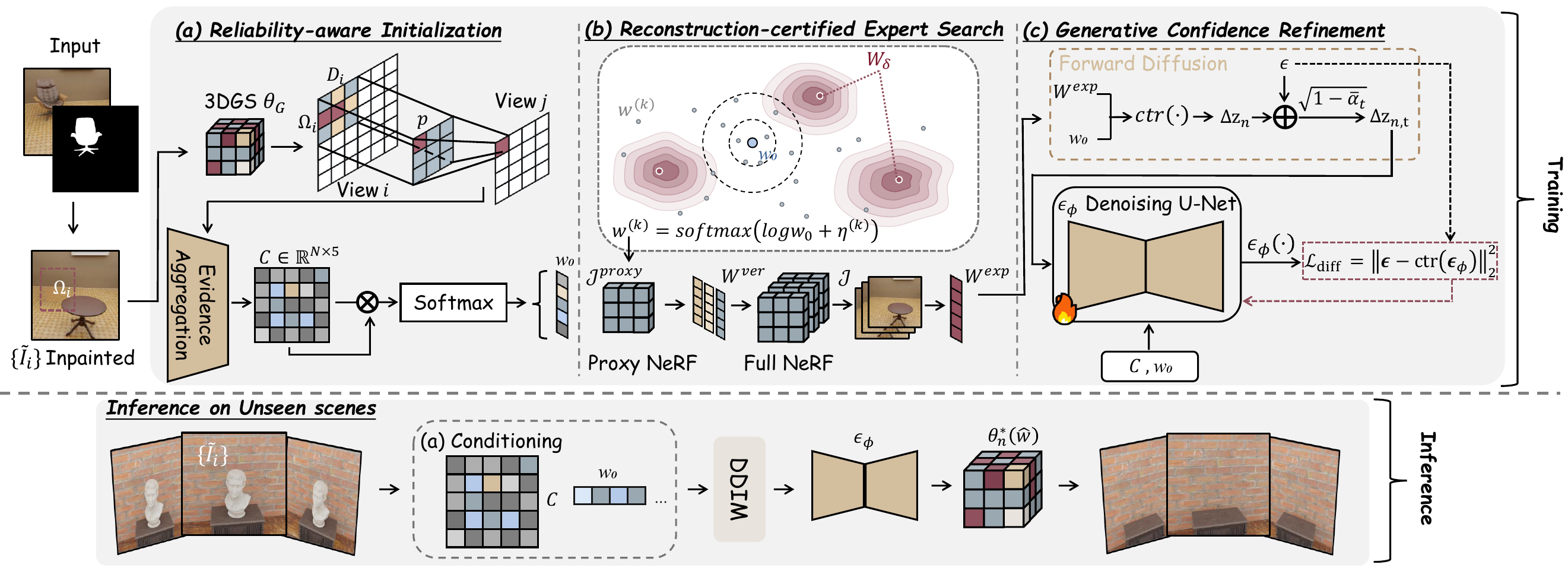}
    \caption{Overview of our framework. \textbf{Training:} (a) reliability cues from a lightweight 3DGS are aggregated into an initial confidence $w_0$ and a cue matrix $C$; (b) candidates perturbed from $w_0$ are screened by proxy NeRFs and certified by full NeRFs to form the expert set $W^{\mathrm{exp}}$; (c) a conditional diffusion model learns the centered-logit refinement $\Delta z$ given $(C, w_0)$. \textbf{Inference:} an unseen scene requires only (a), one DDIM sample, and a single NeRF reconstruction.}
    \label{fig:mainplt}
   \vspace{-1.0em} 
\end{figure*}

\subsection{Problem Formulation \& Overview}
\label{sec:formulation}
Given a multi-view scene $\mathcal{D}=\{(I_i,M_i,\Pi_i)\}_{i=1}^{N}$ with images, target-removal masks, and camera parameters, a pretrained 2D inpainter $F_{\mathrm{inp}}$ completes each view independently, yielding $\widetilde{I}_i=(1-M_i)\odot I_i+M_i\odot F_{\mathrm{inp}}(I_i,M_i)$.
Since these completions are produced without 3D constraints, their reliability
varies across views. We therefore assign each view a confidence $w_i$ that scales the supervision of its inpainted region, while observed pixels remain fully supervised:
\begin{equation}
  \mathcal{L}(\theta;\mathbf{w})=\sum_{i=1}^{N}
  \Big(\mathcal{L}_{i}^{\mathrm{obs}}(\theta)
  +\lambda N w_i\,\mathcal{L}_{i}^{\mathrm{fill}}(\theta)\Big),
  \label{eq:weighted_loss}
\end{equation}
where $\theta$ denotes the parameters of the 3D scene representation
(\eg, a NeRF or 3DGS), and $\mathbf{w}=[w_1,\dots,w_N]^\top$ lies in the
probability simplex $\Delta^{N-1}$. $\mathcal{L}^{\mathrm{obs}}_i$ and $\mathcal{L}^{\mathrm{fill}}_i$ are the
photometric losses between the rendering of $\theta$ at $\Pi_i$ and
$I_i$ within $1-M_i$, and $\widetilde{I}_i$ within $M_i$, respectively.      
The factor $N$ ensures that uniform weighting ($w_i=1/N$) assigns weight
$\lambda$ to every inpainted region.

The quality of a confidence distribution is determined by the reconstruction it induces.
Let $\theta^{\star}(\mathbf{w})=\arg\min_{\theta}\mathcal{L}(\theta;\mathbf{w})$,
and let $\mathcal{J}(\mathbf{w})$ denote the removal error of $\theta^{\star}(\mathbf{w})$ on held-out object-free views.
Directly minimizing $\mathcal{J}$ is impractical for three reasons: 
\textbf{(i)} each evaluation requires a full reconstruction;
\textbf{(ii)} object-free views are unavailable at test time; and
\textbf{(iii)} $\mathcal{J}$ is multimodal, as distinct confidence distributions can attain comparable error. Let $\mathcal{J}^{\star}=\min_{\mathbf{w}\in\Delta^{N-1}}\mathcal{J}(\mathbf{w})$
denote the lowest achievable error. We therefore define the target as the
set of confidence distributions whose error is within a tolerance $\delta\ge 0$ of
$\mathcal{J}^{\star}$:
\begin{equation}
  \mathcal{W}_{\delta}(\mathcal{D})=\big\{\mathbf{w}\in\Delta^{N-1}
  \,\big|\,\mathcal{J}(\mathbf{w})\le\mathcal{J}^{\star}+\delta\big\}.
  \label{eq:near_opt}
\end{equation}
Our goal is to learn a conditional generative model
$p_\phi(\mathbf{w}\mid\mathcal{D})$ whose samples fall into
$\mathcal{W}_{\delta}(\mathcal{D})$ for unseen scenes, without evaluating
$\mathcal{J}$ at test time.

\noindent\textbf{Overview.}
As shown in Fig.~\ref{fig:mainplt}, our framework discovers certified confidence experts offline and distills them into a cross-scene generative model.
A \emph{reliability-aware initialization} (Sec.~\ref{sec:init}) constructs an
initial confidence distribution from lightweight 3DGS cues.
A \emph{reconstruction-certified expert search} (Sec.~\ref{sec:expert})
screens candidate distributions with low-cost proxy reconstructions and
certifies a set of experts with full NeRF.
A \emph{generative confidence refinement} model (Sec.~\ref{sec:diffusion})
learns to generate such experts across scenes with conditional diffusion.
At inference (Sec.~\ref{sec:inference}), an unseen scene requires only the
initialization, one diffusion sample, and a single NeRF reconstruction.

\subsection{Reliability-aware Initialization}
\label{sec:init}
Searching the simplex $\Delta^{N-1}$ from scratch becomes costly as $N$ grows, and $\mathcal{J}$ cannot be evaluated on unseen scenes. We therefore first estimate an initial confidence distribution from reliability cues that are cheap to compute and available for any scene.

\noindent\textbf{Lightweight Scene Prior.}
We adopt 3DGS~\cite{kerbl20233dgs} for its efficient optimization and fast RGB, depth, and visibility rendering. We fit a lightweight 3DGS $\theta_{\mathrm{G}}$ to all inpainted views by minimizing Eq.~\eqref{eq:weighted_loss} with uniform weights $w_i=1/N$, replacing $\lambda$ with $\lambda_{\mathrm{GS}}$. Uniform weighting avoids a circular dependence between scene reconstruction and confidence estimation.
$\theta_{\mathrm{G}}$ serves only as a geometric prior: its rendered depth $D_i$ establishes pixel correspondences between view $i$ and its neighbors $\mathcal{N}_i$, from which we obtain the warped image $\widetilde{I}_{j\to i}$, the warped depth $D_{j\to i}$, and a validity mask for occlusion and out-of-view checks.

\noindent\textbf{Reliability Cues.}
For each view, we compute five cues, which form two groups:
consistency cues $\mathcal{Q}_{\mathrm{c}}=\{\mathrm{geo},\mathrm{pho},\mathrm{dep}\}$
and coverage cues $\mathcal{Q}_{\mathrm{v}}=\{\mathrm{vis},\mathrm{div}\}$,
with $\mathcal{Q}=\mathcal{Q}_{\mathrm{c}}\cup\mathcal{Q}_{\mathrm{v}}$.
Each consistency cue is computed as
\begin{equation}
  c_i^{q}=\exp\Big(-\frac{1}{\kappa_q|\mathcal{N}_i|}
  \sum_{j\in\mathcal{N}_i}E_{ij}^{q}\Big),\quad q\in\mathcal{Q}_{\mathrm{c}},
  \label{eq:cue}
\end{equation}
where $\kappa_q$ is a scale parameter, and $E_{ij}^{\mathrm{geo}}$,
$E_{ij}^{\mathrm{pho}}$, and $E_{ij}^{\mathrm{dep}}$ are the mean
reprojection, color, and depth errors between view $i$ and neighbor $j$ over
$\Omega_i$, the removal mask $M_i$ dilated to include its boundary context,
respectively; the color and depth errors are computed only on
valid correspondences.
The visibility cue $c_i^{\mathrm{vis}}$ is the fraction of pixels in $M_i$
that are observed as unmasked background in at least one neighbor,
indicating how much of the inpainted content is recoverable from real
observations. The diversity cue $c_i^{\mathrm{div}}$ measures the baseline
and viewing-angle complementarity of view $i$ to the others, weighted by
their visible overlap.

\noindent\textbf{Cue Aggregation.}
Each cue is mapped to $r_i^{q}=\mathrm{sigmoid}(\mathrm{norm}(c_i^{q}))$, where $\mathrm{norm}(\cdot)$ is a per-scene z-score normalization. We aggregate the cues into a per-view reliability score $g_i$ by a geometric mean, so that a severely unreliable cue cannot be compensated by the others:
\begin{equation}
  g_i=\Big(\prod_{q\in\mathcal{Q}}r_i^{q}\Big)^{1/5},\qquad
  w_{0,i}=\frac{g_i^{1/\tau}}{\sum_{j=1}^{N}g_j^{1/\tau}},
  \label{eq:init}
\end{equation}
where $\tau$ is a temperature. The initial distribution $\mathbf{w}_0$ is the starting point of the expert search (Sec.~\ref{sec:expert}), and, together with the cue matrix
$\mathbf{C}=[\mathbf{r}_1,\dots,\mathbf{r}_N]^\top\in\mathbb{R}^{N\times5}$
($\mathbf{r}_i=[r_i^{q}]_{q\in\mathcal{Q}}$), conditions the generative model (Sec.~\ref{sec:diffusion}).

\subsection{Reconstruction-certified Expert Search}
\label{sec:expert}
The initial distribution $\mathbf{w}_0$ is computed from lightweight cues without reconstruction feedback, and is thus not guaranteed to fall into $\mathcal{W}_{\delta}$. To obtain reliable supervision for the generative model (Sec.~\ref{sec:diffusion}), we search around $\mathbf{w}_0$ for confidence distributions certified by their reconstruction quality. Since evaluating $\mathcal{J}$ requires held-out object-free views, which are unavailable at inference, this search is performed offline on training scenes $\{\mathcal{D}_n\}$, yielding for each scene a set of experts that approximates $\mathcal{W}_{\delta}(\mathcal{D}_n)$.

\noindent\textbf{Candidate Generation.}
We perturb the initial confidence distribution in logit space, so that every
candidate remains on the simplex:
\begin{equation}
\mathbf{w}_n^{(k)}=\mathrm{softmax}\big(\log\mathbf{w}_{0,n}+\boldsymbol{\eta}^{(k)}\big),
  \label{eq:candidate}
\end{equation}
where $\boldsymbol{\eta}^{(k)}\sim\mathcal{N}(\mathbf{0},s_k^{2}\mathbf{I})$
for $k=1,\dots,K$, and $\{s_k\}$ spans multiple noise scales: small scales
refine $\mathbf{w}_{0,n}$ locally, while large scales explore distant regions
of the simplex. The candidate set is
$\mathcal{W}^{\mathrm{cand}}_n=\{\mathbf{w}_{0,n}\}\cup\{\mathbf{w}_n^{(k)}\}_{k=1}^{K}$.

\noindent\textbf{Reconstruction Certification.}
Although 3DGS enables efficient initialization, its adaptive densification
tends to fit view-inconsistent supervision~\cite{sabour2025spotlesssplats},
which makes reconstruction-based scores less stable. We therefore
instantiate $\theta$ with a NeRF $\theta_{\mathrm{N}}$, whose continuous
representation provides a more reliable assessment~\cite{fang2025nerf},
and evaluate $\mathcal{J}$ on $\theta_{\mathrm{N}}^{\star}(\mathbf{w})$.
For each candidate $\mathbf{w}$, $\theta_{\mathrm{N}}^{\star}(\mathbf{w})$ is
trained with Eq.~\eqref{eq:weighted_loss} from a shared initialization and
evaluated on a fixed set of held-out object-free views, whose camera poses
do not overlap with the input views:
\begin{equation}
  \mathcal{J}(\mathbf{w})=\mathcal{L}_{\mathrm{rgb}}
  +\lambda_{\mathrm{perc}}\mathcal{L}_{\mathrm{perc}}
  +\lambda_{\mathrm{tc}}\mathcal{L}_{\mathrm{tc}},
  \label{eq:certify}
\end{equation}
where all terms are computed on the renderings of
$\theta_{\mathrm{N}}^{\star}(\mathbf{w})$ within the removal masks of these
views: $\mathcal{L}_{\mathrm{rgb}}$ and $\mathcal{L}_{\mathrm{perc}}$ measure
pixel-wise and perceptual discrepancies to the object-free references, and
$\mathcal{L}_{\mathrm{tc}}$ measures the consistency of renderings across
neighboring held-out views, warped with the depth of $\theta_{\mathrm{G}}$.
Since $\mathbf{w}$ affects $\mathcal{J}$ only through the trained NeRF,
$\mathcal{J}$ cannot be lowered by merely reweighting the evaluation.

\noindent\textbf{Proxy-to-full Search.}
Certifying every candidate with a full reconstruction is costly. We first
train a NeRF for each candidate under a short budget and evaluate it as in
Eq.~\eqref{eq:certify}, yielding a proxy objective
$\mathcal{J}^{\mathrm{proxy}}$. The top-ranked candidates under $\mathcal{J}^{\mathrm{proxy}}$ form
$\mathcal{W}^{\mathrm{ver}}_n\subset\mathcal{W}^{\mathrm{cand}}_n$, which are
then certified by $\mathcal{J}$ under the full budget. The proxy ranking
agrees well with the full one (Spearman $\rho=0.82$). Let
$\mathcal{J}_n^{\star}=\min_{\mathbf{w}\in\mathcal{W}^{\mathrm{ver}}_n}\mathcal{J}(\mathbf{w})$
be the lowest certified error. The expert set is then
\begin{equation}
  \mathcal{W}^{\mathrm{exp}}_n=\big\{\mathbf{w}\in\mathcal{W}^{\mathrm{ver}}_n
  \,\big|\,\mathcal{J}(\mathbf{w})\le\mathcal{J}_n^{\star}+\delta\big\},
  \label{eq:expert}
\end{equation}
which serves as an empirical approximation of $\mathcal{W}_\delta(\mathcal{D}_n)$
in Eq.~\eqref{eq:near_opt} and retains multiple distinct confidence
distributions with comparable reconstruction quality. Overall, this search
effectively locates near-optimal confidence distributions: it starts from the
reliability-aware $\mathbf{w}_0$, explores at multiple scales, and certifies
every expert by full NeRF reconstruction against object-free references.
Empirically, experts certified in this way reduce Masked FID and Masked MAE
by 15.3\% and 35.4\% over proxy-certified ones
(Tab.~\ref{tab:expert_supervision_ablation}), and retaining multiple experts
further improves the diffusion model over using only the best one
(Tab.~\ref{tab:generative_confidence}).

\subsection{Generative Confidence Refinement}
\label{sec:diffusion}
The expert search in Sec.~\ref{sec:expert} relies on held-out object-free
views and is therefore only available on training scenes. In this section,
we learn the generative model $p_\phi$ (Sec.~\ref{sec:formulation}) that
produces such experts for unseen scenes from the cues of
Sec.~\ref{sec:init} alone. Since each expert set
$\mathcal{W}^{\mathrm{exp}}_n$ may contain multiple distinct confidence
distributions with comparable reconstruction quality, regressing a single target averages incompatible modes into an invalid compromise (Tab.~\ref{tab:generative_confidence}). We therefore instantiate $p_\phi$ as
a conditional diffusion model~\cite{ho2020denoising}, trained on the expert
sets of all training scenes, which amortizes expensive search across
scenes.

\noindent\textbf{Centered-logit Target.}
During training, we sample an expert
$\mathbf{w}^{\mathrm{exp}}_n\sim\mathrm{Uniform}(\mathcal{W}^{\mathrm{exp}}_n)$.
Since experts are found around $\mathbf{w}_{0,n}$, we represent each as a
refinement of the initialization in logit space:
\begin{equation}
  \Delta\mathbf{z}_n=\mathrm{ctr}\big(\log\mathbf{w}^{\mathrm{exp}}_n-\log\mathbf{w}_{0,n}\big),
  \label{eq:target}
\end{equation}
where $\log$ is element-wise and $\mathrm{ctr}(\cdot)$ subtracts the mean,
\ie, $[\mathrm{ctr}(\mathbf{x})]_i=x_i-\frac{1}{N}\sum_{j=1}^{N}x_j$.
Because adding a constant to all logits leaves the
softmax unchanged, centering removes this redundant degree of freedom while
retaining the relative confidence adjustments, and
$\mathbf{w}^{\mathrm{exp}}_n=\mathrm{softmax}(\log\mathbf{w}_{0,n}+\Delta\mathbf{z}_n)$
is recovered exactly. Accordingly, $p_\phi(\mathbf{w}\mid\mathcal{D})$ is
realized as $p_\phi(\Delta\mathbf{z}\mid\mathbf{C},\mathbf{w}_0)$.

\noindent\textbf{Conditional Diffusion.}
Following DDPM~\cite{ho2020denoising}, we diffuse $\Delta\mathbf{z}_n$ over
steps $t=1,\dots,T$ with centered Gaussian noise,
\begin{equation}
  \Delta\mathbf{z}_{n,t}=\sqrt{\bar{\alpha}_t}\,\Delta\mathbf{z}_n
  +\sqrt{1-\bar{\alpha}_t}\,\boldsymbol{\epsilon},
  \quad
  \boldsymbol{\epsilon}=\mathrm{ctr}(\boldsymbol{\epsilon}'),
  \label{eq:forward}
\end{equation}
where $\bar{\alpha}_t$ is the cumulative noise schedule and
$\boldsymbol{\epsilon}'\sim\mathcal{N}(\mathbf{0},\mathbf{I})$, so that all
noisy states remain in the zero-mean subspace.
A denoiser $\boldsymbol{\epsilon}_\phi$ with parameters $\phi$, which defines
$p_\phi$ through the reverse diffusion process, is conditioned on
$(\mathbf{C}_n,\mathbf{w}_{0,n})$ and trained with
\begin{equation}
  \mathcal{L}_{\mathrm{diff}}=\mathbb{E}_{n,t,\boldsymbol{\epsilon}}
  \big\|\boldsymbol{\epsilon}-\mathrm{ctr}\big(\boldsymbol{\epsilon}_\phi
  (\Delta\mathbf{z}_{n,t},t,\mathbf{C}_n,\mathbf{w}_{0,n})\big)\big\|_2^2 ,
  \label{eq:diff_loss}
\end{equation}
where the prediction is centered in the same way as the noise, and the
expert $\mathbf{w}^{\mathrm{exp}}_n$ defining $\Delta\mathbf{z}_n$ is
resampled at each iteration.

\noindent\textbf{Denoiser Architecture.}
For each view $i$, the denoiser takes the noisy logit refinement $\Delta z_{t,i}$, the normalized cues $\mathbf{r}_i$, and the initial confidence $w_{0,i}$ as a $7$-dimensional input. It is implemented as a 1D convolutional U-Net along the view dimension with self-attention at the bottleneck, so that the refinement of each view depends on all other views. Scenes with different numbers of views are handled by padding with a padding mask, which excludes padded entries from attention, centering, and the loss.

\subsection{Inference}
\label{sec:inference}
Given an unseen scene, we first obtain $(\mathbf{C},\mathbf{w}_0)$ from the
initialization in Sec.~\ref{sec:init}, then draw a single refinement with
DDIM~\cite{song2020denoising} sampling and recover the final confidence
distribution:
\begin{equation*}
  \widehat{\mathbf{w}}=\mathrm{softmax}\big(\log\mathbf{w}_0+\widehat{\Delta\mathbf{z}}\big),\quad
  \widehat{\Delta\mathbf{z}}\sim p_\phi(\Delta\mathbf{z}\mid\mathbf{C},\mathbf{w}_0).
\end{equation*}
Since $p_\phi$ is trained only on certified experts, each of its modes
corresponds to a near-optimal solution, and a single sample suffices.
The final scene $\theta_{\mathrm{N}}^{\star}(\widehat{\mathbf{w}})$ is then
reconstructed with Eq.~\eqref{eq:weighted_loss}. Inference therefore
requires neither object-free views nor expert search.

\section{CoRe-MV: A Controlled Multi-View Object Removal Benchmark}
\label{sec:dataset}

Both reconstruction-certified expert search (Sec.~\ref{sec:expert}) and controlled evaluation require scene-matched object-present and object-free multi-view observations with accurate geometry. However, existing datasets remain limited in scale or supervision  
(Tab.~\ref{tab:dataset_comparison}). General novel-view synthesis datasets~\cite{jensen2014large,ben2019llff,barron2022mip}
provide calibrated multi-view images but no removal-specific supervision. Object-removal  benchmarks~\cite{mirzaei2023spinnerf,wang2026inpaint360gs}
provide object-free references, but each contains only about ten scenes and lacks ground-truth depth. We therefore construct CoRe-MV, which offers five times more scenes than existing removal benchmarks together with complete geometric supervision, and will be publicly released.

\begin{table}[h]
\vspace{-1.0em}
\centering
\caption[Comparison of existing datasets.]{Comparison of existing datasets. \protect\cmark: ground truth; \protect\pmark: partially available; \protect\xmark: unavailable or estimated.}
\label{tab:dataset_comparison}
\vspace{-0.5em}
\setlength{\tabcolsep}{3.2pt}
\renewcommand{\arraystretch}{1.12}
\resizebox{\columnwidth}{!}{
\begin{tabular}{lcccccc}
\toprule
\textbf{Dataset} & \textbf{Scenes} & \textbf{Removal} & \textbf{Object-free GT}
& \textbf{Mask GT} & \textbf{Depth GT} & \textbf{Camera GT} \\
\midrule
DTU            & 124 & \xmark & \xmark & \xmark & \cmark & \cmark \\
LLFF           & 24  & \xmark & \xmark & \xmark & \xmark & \xmark \\
Mip-NeRF 360   & 9   & \xmark & \xmark & \xmark & \xmark & \xmark \\
SPIn-NeRF      & 10  & \cmark & \cmark & \pmark & \xmark & \xmark \\
Inpaint360GS   & 11  & \cmark & \cmark & \xmark & \xmark & \xmark \\
\textbf{CoRe-MV (Ours)} & \textbf{50} & \cmark & \cmark & \cmark & \cmark & \cmark \\
\bottomrule
\end{tabular}
}
\vspace{-1.0em}
\end{table}

\noindent\textbf{Why Synthetic Data.}
Capturing such pairs in the real world requires physically removing the object and re-capturing the scene, which is labor-intensive and prone to illumination changes, exposure variations, and pose misalignment between the two captures. Shadows and reflections cast by the removed object are also difficult to eliminate. In contrast, deleting an object in a graphics engine and re-rendering from identical cameras under identical lighting yields pixel-aligned object-free ground truth, in which the object's shadows and reflections disappear. Exact masks, metric depth, and camera parameters are obtained at no extra cost, and new scenes can be generated at scale.

\begin{figure}[t]
  \centering
  \includegraphics[width=\linewidth]{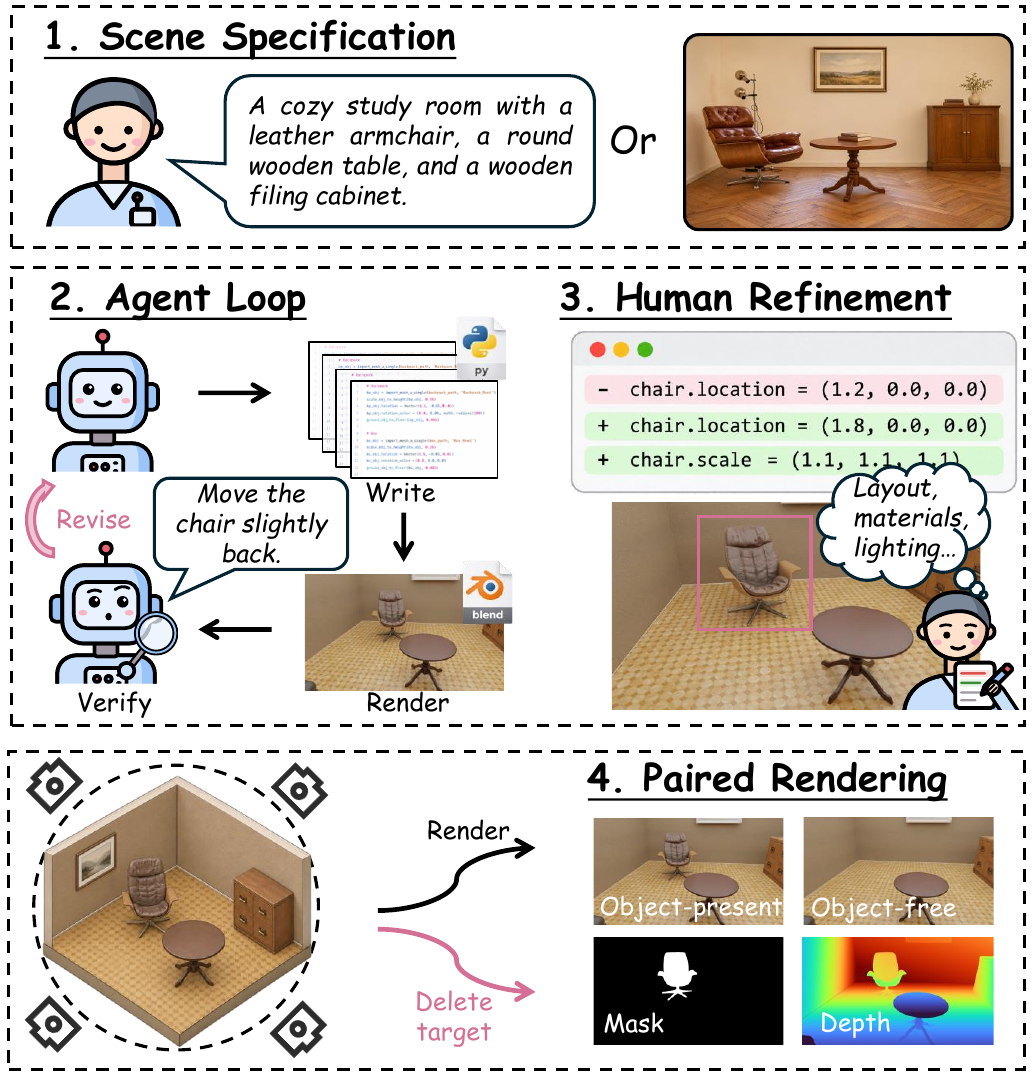}
  \caption{CoRe-MV generation pipeline. An LLM agent iteratively generates and   revises Blender scenes, annotators refine the scenes and removal targets, and   scene-matched object-present and object-free views are rendered with masks,   depth, and camera parameters.}
  \label{fig:CoRe-MV}
  \vspace{-1.0em}
\end{figure}

\noindent\textbf{Generation Pipeline.}
We adapt the VIGA pipeline~\cite{yin2026viga} with GPT-5.6~\cite{openai2026gpt56}
as the agent (Fig.~\ref{fig:CoRe-MV}). Given a scene description or reference image, the agent iteratively writes, executes, renders, verifies, and revises Blender scripts. Human annotators then adjust the generated scripts to refine the scene layout, materials, lighting, and removal targets.
From the same scene configuration, we render object-present input views and, after deleting the removal target, object-free reference views, together with pixel-accurate masks, metric depth, and camera intrinsics and extrinsics.

\noindent\textbf{Statistics.}
CoRe-MV contains 50 scenes (35 indoor and 15 outdoor) covering both 360$^\circ$ and forward-facing camera trajectories. Each scene provides 60 object-present input views and 40 held-out object-free
views at a resolution of $4032\times2268$. CoRe-MV also covers the widest range of removal scales among existing benchmarks: scene-wise mean mask ratios range from 0.13\% to over 15\%, with
individual views reaching 20.4\%, whereas SPIn-NeRF and Inpaint360GS concentrate on medium- and small-sized masks, respectively. 

\section{Experiment}

\subsection{Experimental Setup}
\noindent\textbf{Datasets and Splits.}
We evaluate our method on CoRe-MV, Inpaint360GS, and SPIn-NeRF. CoRe-MV contains 50 scenes, of which 40 are used for training and 10 for testing. Among the 11 Inpaint360GS scenes, 5 are used for training and the remaining 6 for testing. All 10 SPIn-NeRF scenes are reserved for cross-dataset evaluation. We jointly train a single generative confidence refinement model using the 40 CoRe-MV training scenes and the 5 Inpaint360GS training scenes. All datasets are split at the scene level, with no overlap between training and test scenes. For training scenes, object-free reference views are used only for the offline expert certification (Sec.~\ref{sec:expert}). Test references are used exclusively for final evaluation and are never accessed during training, expert construction, model selection, or inference. For both CoRe-MV and Inpaint360GS, the input and held-out object-free reference views are predefined within each scene and correspond to non-overlapping camera poses.

\noindent\textbf{Baselines.} We compare our method with five representative multi-view object removal and 3D inpainting approaches: SPIn-NeRF~\cite{mirzaei2023spinnerf}, Weder et al.~\cite{weder2023removing}, NeRFiller~\cite{weber2023nerfiller}, Inpaint360GS~\cite{wang2026inpaint360gs}, and GOR-IS~\cite{zhao2026goris}. They cover complementary paradigms, including perceptual inpainting followed by NeRF reconstruction, confidence-guided view refinement, generative multi-view scene completion, 3DGS-based 360-degree object removal, and intrinsic-space 3DGS object removal, respectively. All baselines are evaluated using their original pipelines and recommended configurations, including their native inpainting components. Since our method is agnostic to the 2D inpainter $F_{\mathrm{inp}}$, we report two variants: \emph{Ours (LaMa)} with the feed-forward LaMa~\cite{LaMa2022} and \emph{Ours (PowerPaint)} with the diffusion-based PowerPaint~\cite{zhuang2024task}. All experiments are conducted on a single NVIDIA RTX 4090 GPU, where generating the confidence distribution for an unseen scene with 60 input views takes 9.2\,s on average.

\noindent\textbf{Evaluation Metrics.}
We report PSNR, LPIPS~\cite{zhang2018unreasonable}, and FID~\cite{heusel2017gans} for overall quality, and Masked LPIPS (M-LPIPS), Masked FID (M-FID), and Masked MAE (M-MAE) within the removal regions against object-free references. Multi-view consistency is measured by a depth-guided warping error (Warp Err.)~\cite{godard2019digging}, which reprojects pixels into adjacent views and compares them within valid overlapping removal regions.

\vspace{0.0em}
\subsection{Quantitative and Qualitative Results}
\label{sec:main_results}

\begin{table*}[t]
\centering

{\fontsize{9pt}{10pt}\selectfont
\setlength{\tabcolsep}{3pt}
\renewcommand{\arraystretch}{0.95}
\setlength{\aboverulesep}{1pt}
\setlength{\belowrulesep}{1pt}
\caption{Quantitative comparison with representative 3D object removal methods. The best and second-best results are highlighted in dark and light shading, respectively, with the best also in \textbf{bold}.}
\label{tab:quantitative}
\begin{tabularx}{\textwidth}{ll*{7}{>{\centering\arraybackslash}X}}
\toprule
Dataset & Method & PSNR $\uparrow$ & LPIPS $\downarrow$ & M-LPIPS $\downarrow$ & FID $\downarrow$ & M-FID $\downarrow$ & M-MAE $\downarrow$ & Warp Err. $\downarrow$\\
\midrule
\multirow{7}{*}{SPIn-NeRF}
& SPIn-NeRF & 20.11 & 0.5055 & 0.5097 & 163.17 & 189.48 & 0.091 & 0.0526 \\
& NeRFiller & 25.20 & 0.4964 & 0.5430 & 110.98 & 224.54 & 0.123 & 0.0535 \\
& Weder et al. & 23.93 & 0.4558 & 0.4773 & 101.72 & 141.63 & 0.084 & 0.0439 \\
& Inpaint360GS & 23.41 & 0.4233 & 0.4507 & 122.74 & 137.57 & 0.097 & 0.0369 \\
& GOR-IS & 22.91 & 0.4682 & 0.5370 & 220.36 & 221.26 & 0.104 & 0.0657 \\
\cmidrule{2-9}
& Ours (PowerPaint) & \second{26.04} & \first{0.3970} & \first{0.4038} & \first{73.63} & \second{106.31} & \first{0.074} & \second{0.0342} \\
& Ours (LaMa) & \first{27.77} & \second{0.4021} & \second{0.4305} & \second{81.62} & \first{103.06} & \first{0.074} & \first{0.0307} \\
\midrule
\multirow{7}{*}{Inpaint360GS}
& SPIn-NeRF & 19.36 & 0.4802 & 0.5149 & 199.32 & 217.78 & 0.186 & 0.0431 \\
& NeRFiller & 22.70 & 0.4765 & 0.4814 & 152.83 & 177.99 & 0.121 & 0.0263 \\
& Weder et al. & 22.94 & 0.4716 & 0.4920 & 158.17 & 162.34 & 0.164 & 0.0308 \\
& Inpaint360GS & 25.23 & 0.4137 & 0.4483 & 73.86 & 123.17 & 0.090 & 0.0182 \\
& GOR-IS & 23.51 & 0.4096 & 0.4887 & 159.15 & 203.83 & 0.083 & 0.0566 \\
\cmidrule{2-9}
& Ours (PowerPaint) & \second{25.44} & \first{0.3629} & \first{0.4158} & \second{65.69} & \second{108.93} & \second{0.066} & \second{0.0177} \\
& Ours (LaMa) & \first{27.20} & \second{0.3830} & \second{0.4239} & \first{58.42} & \first{96.06} & \first{0.058} & \first{0.0141} \\
\midrule
\multirow{7}{*}{CoRe-MV}
& SPIn-NeRF & 23.26 & 0.4641 & 0.4715 & 151.33 & 176.37 & 0.094 & 0.0326 \\
& NeRFiller & 26.30 & 0.4828 & 0.5116 & 117.31 & 181.56 & 0.113 & 0.0227 \\
& Weder et al. & 28.72 & 0.3935 & 0.4228 & 73.01 & 105.69 & 0.088 & 0.0214 \\
& Inpaint360GS & 25.09 & 0.4012 & 0.4366 & 133.83 & 141.98 & 0.104 & 0.0190 \\
& GOR-IS & 28.71 & 0.3833 & 0.4290 & 113.91 & 137.99 & 0.070 & 0.0557 \\
\cmidrule{2-9}
& Ours (PowerPaint) & \second{29.42} & \first{0.3520} & \first{0.3724} & \first{49.12} & \first{88.26} & \second{0.064} & \second{0.0173} \\
& Ours (LaMa) & \first{31.61} & \second{0.3704} & \second{0.3935} & \second{55.52} & \second{91.06} & \first{0.053} & \first{0.0148} \\
\bottomrule
\end{tabularx}
}
\vspace{-0.5em}
\end{table*}

Tab.~\ref{tab:quantitative} presents quantitative comparisons on three multi-view object removal benchmarks. Both variants of our method outperform all baselines on every metric across the three benchmarks. Compared with the best baseline result for each metric, Ours (LaMa), which uses the same type of inpainter as most baselines, reduces M-FID, M-MAE, and Warp Err.\ by an average of 20.3\%, 22.1\%, and 20.5\%, respectively. The two variants also exhibit complementary strengths: Ours (PowerPaint) achieves the best LPIPS and M-LPIPS on all benchmarks, benefiting from the more realistic content of diffusion-based inpainting, whereas Ours (LaMa) achieves the best PSNR, M-MAE, and Warp Err., as its completions vary less across views.

\begin{figure*}[t]
    \centering
    \includegraphics[width=1\linewidth]{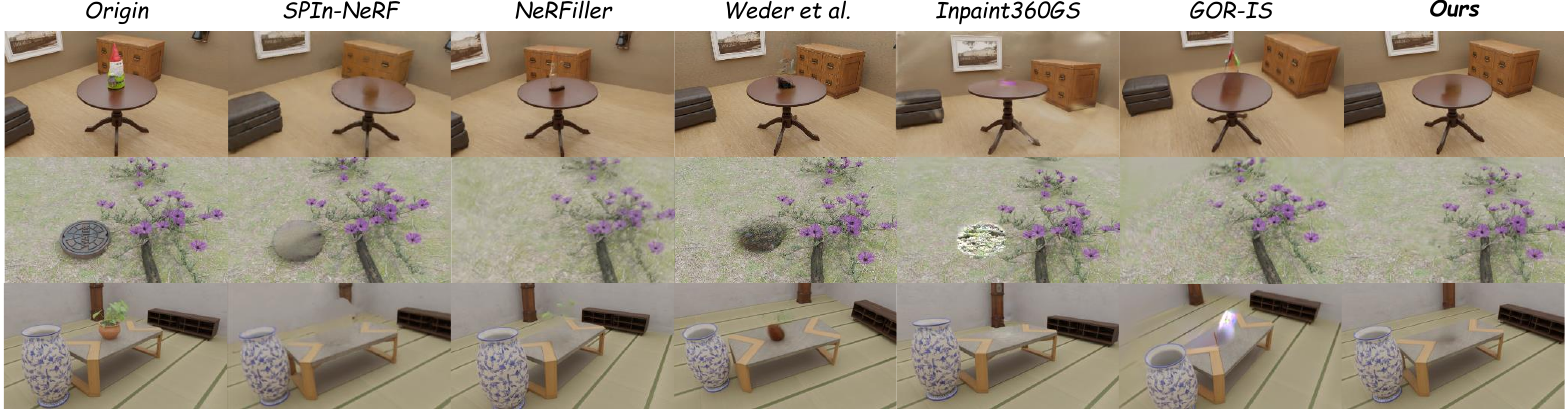}
    \caption{Qualitative comparison with representative multi-view object removal methods. Our method produces cleaner object removal and more coherent background reconstruction, with fewer residual artifacts and structural distortions.}
    \label{fig:result}
    \vspace{-1.0em}
\end{figure*}

Fig.~\ref{fig:result} shows qualitative comparisons on representative indoor and outdoor scenes. Existing methods often leave visible object remnants, introduce blurred or distorted background structures, or generate textures inconsistent with surrounding observations. These artifacts are particularly noticeable around object boundaries and in regions containing repetitive geometry or fine-grained textures. In contrast, our method produces cleaner removal boundaries and recovers more coherent background appearance across different views, yielding results visually closer to the object-free ground truth.

\subsection{Analysis of Generative Confidence Modeling}
\label{sec:generative_analysis}

This experiment investigates whether the performance gain comes from multi-expert supervision alone, from allowing multiple predictions, or from modeling the expert distribution generatively. We compare MLP, multi-hypothesis MLP, CVAE, and conditional diffusion on the CoRe-MV test set using Ours (LaMa). The single-expert setting retains the confidence distribution with the lowest full-NeRF objective for each training scene, whereas the multi-expert setting uniformly samples from its certified expert set. All models use the same scene conditions, the same initialization (Sec.~\ref{sec:init}), centered-logit representation, and final reconstruction protocol. The multi-hypothesis MLP predicts multiple candidates using a winner-takes-all loss and selects one with a confidence head trained only on training scenes. The CVAE and diffusion model each generate one sample at inference. No variant accesses object-free test references or performs per-scene expert search.

\begin{table}[t]
\centering
\caption{Comparison of confidence prediction models under single- and multi-expert supervision on CoRe-MV. The best and second-best results are highlighted in dark and light shading.}
\label{tab:generative_confidence}
\resizebox{\columnwidth}{!}{
\begin{tabular}{cc|cccc}
\toprule
Expert Set & Model & M-LPIPS $\downarrow$ & M-FID $\downarrow$ & M-MAE $\downarrow$ & Warp Err. $\downarrow$ \\
\midrule
Single   & MLP            & 0.4401 & 124.46 & 0.131 & 0.0283 \\
Multiple & MLP            & 0.4613 & 139.86 & 0.115 & 0.0375 \\
Multiple & Multi-Hyp. MLP & 0.4541 & 121.89 & 0.113 & 0.0226 \\
\midrule
Single   & CVAE           & 0.4388 & 121.97 & 0.127 & 0.0232 \\
Multiple & CVAE           & \second{0.4152} & \second{106.62} & \second{0.087} & \second{0.0183} \\
\midrule
Single   & Diffusion      & 0.4303 & 125.98 & 0.120 & 0.0214 \\
Multiple & Diffusion      & \first{0.3935} & \first{91.06} & \first{0.053} & \first{0.0148} \\
\bottomrule
\end{tabular}
}
\vspace{-1.5em}
\end{table}

As shown in Tab.~\ref{tab:generative_confidence}, the models perform similarly under single-expert supervision. With multiple experts, the single-output MLP improves M-MAE but degrades M-LPIPS, M-FID, and Warp Err., indicating a conservative compromise between distinct expert targets. The multi-hypothesis MLP improves M-FID and cross-view consistency, confirming that multiple predictions alleviate mode averaging. CVAE further improves all metrics, while conditional diffusion achieves the best overall results. Among the evaluated predictors, diffusion therefore most effectively utilizes multiple reconstruction-valid confidence solutions.

\subsection{Ablation Study \& Further Analysis}
\label{sec:ablation}

\noindent\textbf{Effect of Reliability Cues.}
We investigate the contribution of each reliability cue in Sec.~\ref{sec:init} by removing it from the cue aggregation and the cue matrix while keeping the remaining pipeline unchanged. All variants use Ours (LaMa) and are evaluated on the CoRe-MV test set. As shown in Tab.~\ref{tab:condition_ablation}, removing any cue degrades performance, confirming that the five cues provide complementary reliability information. Removing the geometric cue causes the largest degradation in M-LPIPS, M-MAE, and Warp Err., indicating that geometric consistency is critical for identifying reliable inpainted views. The depth and visibility cues provide spatial and observation-aware information, while the diversity cue has the largest impact on M-FID, reflecting its role in ensuring effective view coverage. By jointly considering all five cues, the full model performs best across all metrics.

\begin{table}[h]
\centering
\caption{Ablation study on reliability cues on CoRe-MV. The best results are highlighted in dark shading.}
\label{tab:condition_ablation}
\resizebox{\columnwidth}{!}{
\begin{tabular}{c|cccc}
\toprule
Cue & M-LPIPS $\downarrow$ & M-FID $\downarrow$ & M-MAE $\downarrow$ & Warp Err. $\downarrow$ \\
\midrule
w/o Geometry    & 0.4222 & 94.06 & 0.093 & 0.0173 \\
w/o Photometric & 0.4108 & 93.88 & 0.061 & 0.0154 \\
w/o Depth       & 0.4198 & 96.03 & 0.077 & 0.0169 \\
w/o Visibility  & 0.4130 & 96.24 & 0.079 & 0.0156 \\
w/o Diversity   & 0.4047 & 97.29 & 0.056 & 0.0152 \\
\midrule
Full            & \first{0.3935} & \first{91.06} & \first{0.053} & \first{0.0148} \\
\bottomrule
\end{tabular}
}
\vspace{-0.5em}
\end{table}

\noindent\textbf{Effect of Continuous Confidence Modeling.}
We construct binary view-selection variants from the final distribution $\widehat{\mathbf{w}}$ of Ours (LaMa) on CoRe-MV: the 60 input views are ranked by $\widehat{\mathbf{w}}$, and only the top-$K_{\mathrm{keep}}$ ($K_{\mathrm{keep}}\in\{15,30,45\}$) retain inpainted supervision with uniform confidence, i.e., the binary case of Eq.~\eqref{eq:weighted_loss}. Observed pixels remain fully supervised, so the variants differ only in whether relative confidence values are preserved. As shown in Tab.~\ref{tab:continuous_confidence}, retaining more views helps, confirming that hard discarding removes useful observations, yet all binary variants remain far inferior to ours and are even worse than uniform confidence on most metrics (Tab.~\ref{tab:expert_supervision_ablation}). Since all variants share the same ranking, the gain comes from preserving relative confidence values.

\begin{table}[h]
\centering
\caption{Ablation study on continuous confidence modeling on CoRe-MV. The best results are highlighted in dark shading.}
\label{tab:continuous_confidence}
\resizebox{\columnwidth}{!}{
\begin{tabular}{c|c|cccc}
\toprule
Strategy & Configuration & M-LPIPS $\downarrow$ & M-FID $\downarrow$ & M-MAE $\downarrow$ & Warp Err. $\downarrow$ \\
\midrule
Binary & Top 15 & 0.5934 & 280.65 & 0.241 & 0.0727 \\
Binary & Top 30 & 0.4828 & 204.62 & 0.177 & 0.0318 \\
Binary & Top 45 & 0.4735 & 189.52 & 0.150 & 0.0271 \\
\midrule
Continuous (Ours) & All 60 & \first{0.3935} & \first{91.06} & \first{0.053} & \first{0.0148} \\
\bottomrule
\end{tabular}
}
\vspace{-1.0em}
\end{table}

\noindent\textbf{Effect of Expert Supervision Quality.}
We compare four variants of Ours (LaMa) on CoRe-MV: \emph{Uniform Confidence} ($w_i=1/N$); \emph{Initialization Only} ($\mathbf{w}_0$ from Sec.~\ref{sec:init}); and two diffusion models that share the same architecture, training, and inference but are trained on different expert sets, namely proxy-selected distributions (\emph{Proxy-Expert Model}) or experts further certified by full NeRF (\emph{Full-Expert Model}). No variant uses object-free test references or per-scene search. As shown in Tab.~\ref{tab:expert_supervision_ablation}, uniform confidence performs worst, indicating that inpainted views should not contribute equally. The reliability-aware initialization substantially improves all metrics, and proxy-certified experts bring further gains. The Full-Expert Model performs best, reducing M-FID and M-MAE by 15.3\% and 35.4\% over the Proxy-Expert Model; since the two differ only in their training experts, this gain stems from expert supervision quality.

\begin{table}[h]
\centering
\caption{Effect of expert supervision quality on CoRe-MV. The best results are highlighted in dark shading.}
\label{tab:expert_supervision_ablation}
\resizebox{\columnwidth}{!}{
\begin{tabular}{c|cccc}
\toprule
Variant & M-LPIPS $\downarrow$ & M-FID $\downarrow$ & M-MAE $\downarrow$ & Warp Err. $\downarrow$ \\
\midrule
Uniform Confidence        & 0.4699 & 190.65 & 0.136 & 0.0264 \\
Initialization Only       & 0.4283 & 131.23 & 0.108 & 0.0180 \\
Proxy-Expert Model        & 0.4142 & 107.52 & 0.082 & 0.0167 \\
\midrule
Full-Expert Model (Ours)  & \first{0.3935} & \first{91.06} & \first{0.053} & \first{0.0148} \\
\bottomrule
\end{tabular}
}
\vspace{-0.5em}
\end{table}

\begin{figure}[h]
    \centering
    \includegraphics[width=1\linewidth]{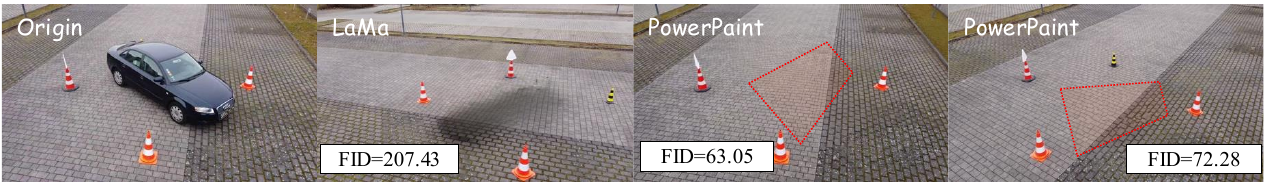}
    \caption{LaMa's single-view inpainting result and PowerPaint's inpainting results across views under large removal masks.}
    \label{fig:2dinpaitcomp}
    \vspace{-1.5em}
\end{figure}

\noindent\textbf{2D Inpainting Backbone Analysis.}
As shown in Fig.~\ref{fig:2dinpaitcomp}, for large masks LaMa produces dark, over-smoothed completions, whereas the diffusion-based PowerPaint~\cite{zhuang2024task} yields more plausible single-view content but inconsistent textures across views. These traits carry over to Tab.~\ref{tab:quantitative}: Ours (PowerPaint) attains better perceptual quality, while Ours (LaMa) attains higher pixel accuracy and consistency. Both outperform all baselines, showing that our framework is inpainter-agnostic, while stronger single-view inpainting alone does not remove cross-view reliability variations. As PowerPaint takes on average about 1\,min per view versus 1\,s for LaMa, we use LaMa by default.

\section{Conclusion}

In this work, we formulate multi-view object removal as continuous confidence modeling over independently inpainted views. We obtain multiple reconstruction-certified confidence solutions and distill them into a cross-scene conditional diffusion model, enabling direct refinement for unseen scenes without repeated test-time search. Experiments on three benchmarks demonstrate improved removal quality and cross-view consistency. We also introduce CoRe-MV, a synthetic dataset with scene-matched supervision and complete geometric annotations.

\section*{LLM Usage Statement}
LLMs and generative AI tools were used in this work as follows.
\textbf{(1) Dataset construction.} GPT-5.6~\cite{openai2026gpt56} serves as the agent in our CoRe-MV generation pipeline (Sec.~\ref{sec:dataset}), iteratively writing, executing, verifying, and revising Blender scene scripts; all generated scenes and removal targets were inspected and refined by human annotators.
\textbf{(2) Writing.} ChatGPT 6 was used for grammar polishing.
\textbf{(3) Code.} ChatGPT 5.5 was used to help debug the implementation code.
\textbf{(4) Figures.} The robot and human icons in Fig.~\ref{fig:CoRe-MV} were generated by ChatGPT 6; all other figure content was created by the authors.
LLMs were not used to generate research ideas, design the method, or produce experimental results. All technical content, numbers, and citations were written or verified by the authors, who take full responsibility for the paper.

{
    \small
    \bibliographystyle{ieeenat_fullname}
    \bibliography{main}
}

\end{document}